%% file: main.tex
\documentclass[letterpaper]{article}
\usepackage[preprint]{aaai2027}
\usepackage[hyphens]{url}
\usepackage{graphicx}
\usepackage{natbib}
\usepackage{caption}
\usepackage{booktabs}
\usepackage{multirow}
\usepackage{amsmath,amssymb}
\usepackage{algorithm}
\usepackage{algorithmic}
\usepackage{microtype}

\title{Symbolic Harness: A Topology-Agnostic \\ Derive-and-Reason Framework for Analog Design}

\author{
    Mingzhen Li\textsuperscript{\rm 1,4},
    Yao Lai\textsuperscript{\rm 1},
    Bo Li\textsuperscript{\rm 2},
    Guoyong Shi\textsuperscript{\rm 3},
    Bei Yu\textsuperscript{\rm 1,4}
}
\affiliations{
    \textsuperscript{\rm 1}Department of Computer Science and Engineering, The Chinese University of Hong Kong, Hong Kong, China\\
    \textsuperscript{\rm 2}Hangzhou Institute of Technology, Xidian University, Hangzhou, China\\
    \textsuperscript{\rm 3}Shanghai Jiao Tong University, Shanghai, China\\
    \textsuperscript{\rm 4}Primarius Technologies Company Ltd., Shanghai, China
}

\begin{document}

\maketitle
\begingroup
\makeatletter
\long\def\@makefntext#1{\noindent #1}
\makeatother
\renewcommand{\thefootnote}{}
\footnotetext{Accepted at AAAI 2027.\\
Code at \url{https://github.com/leemzmz/SymbolicHarness}.}
\endgroup

\input{doc/abstract.tex}

\input{doc/ch01_introduction.tex}

\input{doc/ch02_background.tex}

\input{doc/ch03_method.tex}
\input{doc/ch04_experiments.tex}
\input{doc/ch05_conclusion.tex}

\bibliography{
    ref/ckt_design,
    ref/eda_ai,
    ref/eda_classic,
    ref/eda_symbolic,
    ref/misc,
    ref/our_works,
    ref/addon}

\end{document}

%% file: doc/abstract.tex
\begin{abstract}
Analog circuit design is a reasoning-intensive process 
that requires designers to analyze circuit behavior.
Large language models (LLMs) have advanced analog design automation, 
but existing methods face a fundamental trade-off: 
simulation-driven approaches can be applied across topologies 
but lack analytical reasoning, 
whereas knowledge-retrieval approaches support analytical reasoning 
but rely on manually constructed rules or previously documented knowledge.
A general reasoning framework must instead 
derive analytical knowledge directly from the circuit.
This paper presents \textbf{Symbolic Harness}, 
a topology-agnostic framework for analog design reasoning.  
It uses a symbolic engine to derive analytical equations 
from netlists and compiles them
into a reasoning-oriented intermediate representation (IR)
that explicitly exposes behavioral roles and 
controllable parameter dependencies. 
LLMs reason over this structured IR to generate verifiable design actions.
Across eight LLMs and 30 operational amplifier topologies,
Symbolic Harness achieves a 92.5\% design success rate under deterministic validation,
versus 50.4\% with numerical feedback,
and 65.4\% with retrieval.
Beyond pass rate, 
it yields higher-quality designs and explanations that better match verified circuit behavior, 
with repeated runs confirming strong robustness across diverse LLMs.
\end{abstract}


%% file: doc/ch01_introduction.tex
\section{Introduction}

Automating analog circuit design has been a long-standing challenge.
Unlike digital design, where synthesis and verification are highly
automated, analog design remains deeply dependent on expert knowledge,
iterative reasoning, and analytical understanding of circuit behavior
\cite{Gray-Analog-Book-2009,Razavi-CMOS-Book-2016}.
This knowledge-rich nature is most evident in topology design, 
one of the earliest and most consequential stages
of the analog design flow.
At this stage, only limited quantitative evidence is available, yet
topology decisions strongly shape the design space of downstream tasks.

\begin{figure}[t]
\centering
\includegraphics[width=0.9\columnwidth]{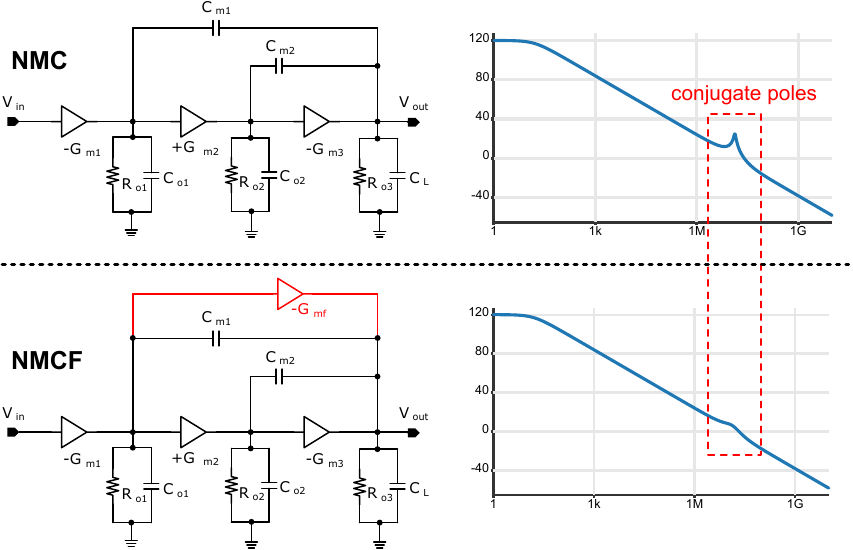}
\caption{Two 3-stage Op-Amp topologies
that differ by a single feedforward path ($G_{mf}$, in red).
Under identical parameter settings,
the extra feedforward path substantially suppresses the
peaking caused by conjugate poles.}
\label{fig:nmc_nmcf_example}
\end{figure}

Figure~\ref{fig:nmc_nmcf_example}
illustrates two operational-amplifier (Op-Amp) topologies: 
Nested Miller Compensation (NMC)
\cite{Huijsing-NMC-1985} 
and NMC with feedforward compensation (NMCF)
\cite{Leung-NMCF-2001}.
The two topologies differ by only a single feedforward path, 
which substantially changes their frequency-domain behavior 
under identical parameter settings.
Experienced analog designers can anticipate this
topology-to-performance relationship without relying on extensive
simulation.
They first \textbf{derive} the transfer function of the given topology
and then \textbf{reason} about its pole-zero (PZ) behavior.
This derive-and-reason process reveals performance boundaries and
parameter dependencies, 
thereby providing design constraints for downstream tasks.

Recent LLM-based analog design methods 
have explored different ways
to provide context for design reasoning.
Simulation-driven methods, such as
AnalogCoder~\cite{Lai-AnalogCoder-2024}, 
AnaFlow~\cite{Gielen-AnaFlow-2025}, 
LEDRO~\cite{Kochar-LEDRO-2025}, 
EEsizer~\cite{Liu-EEsizer-TCAS1-2026}, 
AutoSizer~\cite{Yu-AutoSizer-2026},
and TopoSizing~\cite{Wei-TopoSizing-2026},
use LLMs to reason over simulation results 
and external execution feedback.
Knowledge-retrieval methods, including 
Artisan~\cite{Chen-Artisan-DAC-2024}, 
AMSnet-KG~\cite{Shi-AMSnet-2024},
AmpAgent~\cite{Liu-AmpAgent-2024}, 
and Atelier~\cite{Fudan-Atelier-2026}, 
on the other hand,
let the LLM reason by providing external design knowledge through
pre-built sources.
These methods demonstrate the potential of LLMs for analog design reasoning,
but they still fall short of enabling LLMs to reason like experienced
designers.
Simulation-driven methods do not leverage interpretable analytical knowledge,
whereas the generality of knowledge-retrieval methods is constrained by the
coverage of existing knowledge sources.

Existing symbolic analysis methods
\cite{
	Richard-DDD-TCAD-2000,
	Shi-GPDD-2013,
	Li-Shi-TCAD-2025}
provide a foundation for automatically deriving
interpretable symbolic expressions from circuit netlists.
However,
to the best of our knowledge, 
symbolic analysis has not previously been integrated with LLMs 
to support analog design reasoning.
Moreover, the design knowledge encoded in raw symbolic expressions remains implicit 
and requires expert interpretation. 
An LLM-oriented intermediate representation (IR) 
is therefore needed to make this knowledge actionable.

To enable an expert-like \textbf{derive-and-reason} process for analog design, 
our main contributions are:
\begin{itemize}
	\item \textbf{A general framework for analog topology design reasoning.}
	We formulate analog topology design as a hybrid reasoning process,
	in which symbolic knowledge is automatically derived from each input netlist
	and compiled into actionable representations that enable an LLM to make
	well-grounded design decisions.

	\item \textbf{A symbolic IR for LLM reasoning.}
	We introduce a reasoning-oriented symbolic IR 
	that compiles raw topology-specific equations into explicit, 
	structured, and actionable evidence,
	thereby enabling consistent
	topology reasoning across different LLMs.

	\item \textbf{A benchmark and infrastructure for analog design reasoning.}
	Multistage Op-Amps exhibit complex PZ behavior
	that reflects the reasoning-intensive circuit analysis
	defining analog design.
	We therefore establish a derive-and-reason benchmark
	of 30 such topologies:
	20 designs from high-tier publications 
	and 10 novel designs with comparable complexity.
	We develop a symbolic analysis SDK
	(\url{symbolic-lite.com}) to support future research.
\end{itemize}

%% file: doc/ch02_background.tex
\section{Background}

\subsection{Analytical Reasoning in Analog Design}

\begin{figure}[t]
\centering
\includegraphics[width=0.9\columnwidth]{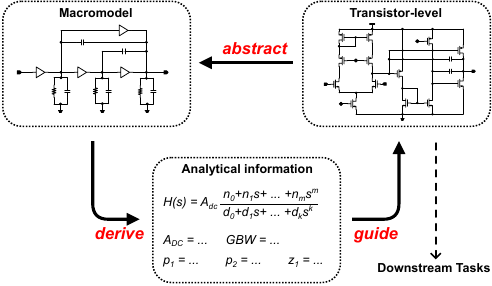}
\caption{Manual derive-and-reason flows centered on a macromodel, from
which analytical expressions are derived to guide transistor-level design. 
The macromodel can be abstracted from an existing circuit or serve as the starting
point for topology synthesis.}
\label{fig:manual_analog_flow}
\end{figure}

As illustrated in Figure~\ref{fig:manual_analog_flow},
analog front-end manual design generally follows one of two flows:
\begin{itemize}
    \item
    For an existing transistor-level circuit,
    experienced designers first construct a macromodel
    that abstracts device-level details
    while preserving key nodes and dominant signal paths.
    Analytical information derived from the macromodel
    is then used for guiding downstream transistor-level tasks 
    such as sizing.
    \item
    For topology synthesis,
    experienced designers similarly begin with a macromodel.
    Transistor-level realization is considered only
    after the macromodel is well analyzed,
    thereby avoiding blind topology enumeration.
\end{itemize}
In both design flows, 
macromodeling and analytical reasoning
serve as essential intermediate steps,
directly reflecting the knowledge-rich nature of analog design.

Specifically, at the macromodel level,
designers focus on basic performance specifications,
such as 
$A_{DC}$ (DC gain), 
GBW (gain-bandwidth product), and
PM (phase margin).
The derived PZ expressions provide explicit,
topology-specific evidence for design reasoning, including
\begin{itemize}
    \item
    eliminating right-half-plane (RHP) poles for stability;
    \item
    exploiting PZ cancellation to improve PM and GBW;
    \item
    avoiding poorly damped conjugate pole pairs to improve transient response.
\end{itemize}
Such evidence directly guides how the behavioral parameters
should be adjusted,
leading to analytically justified design actions
rather than inferring parameter mechanisms indirectly from simulation results.

Considering the two Op-Amp topologies in
Figure~\ref{fig:nmc_nmcf_example},
the two non-dominant poles of NMC are given by
\begin{equation}
    \small
    \begin{gathered}
        p_2
        =
        \frac{G_{m3}G_{m2}}
        {(G_{m3}-G_{m2})C_{m2}}, \quad
        p_3
        =
        \frac{G_{m3}-G_{m2}}{C_L},
    \end{gathered}
    \label{eq:NMC_p2p3}
\end{equation}
while for NMCF
the corresponding poles become
\begin{equation}
    \small
    \begin{gathered}
        p_2
        =
        \frac{G_{m3}G_{m2}}
        {(\boldsymbol{G_{mf}}+G_{m3}-G_{m2})C_{m2}}, \\
        p_3
        =
        \frac{\boldsymbol{G_{mf}}+G_{m3}-G_{m2}}{C_L}.
    \end{gathered}
    \label{eq:NMCF_p2p3}
\end{equation}
The term $G_{mf}$
explicitly reveals the role of the feedforward path in NMCF
in shaping the high-frequency behavior.
It not only
increases the separation of
the non-dominant poles (avoiding conjugate poles)
but also makes it easier to avoid RHP poles.
Moreover, $G_{mf}$ also appears in the zero expression of NMCF:
\begin{equation}
    \small
    \begin{gathered}
        z_1
        =
        \frac{G_{m3}G_{m2}}
        {(\boldsymbol{G_{mf}}-G_{m2})C_{m2}},
    \end{gathered}
    \label{eq:NMCF_z1}
\end{equation}
enabling a controllable PZ-cancellation configuration.
The above analysis requires no simulation,
no parameter sweep,
and can be directly acquired from the derived expressions.

\begin{figure*}[t]
\centering
\includegraphics[width=0.8\textwidth]{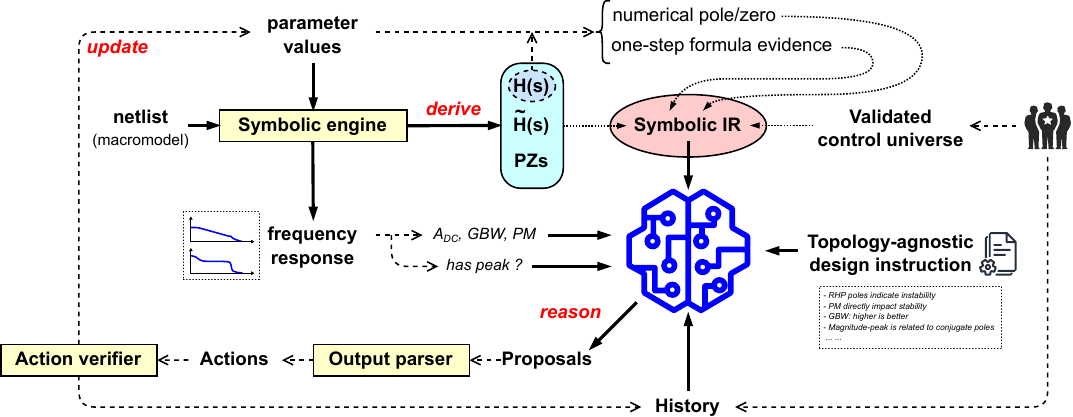}
\caption{Overview of the Symbolic Harness. The symbolic engine derives
raw symbolic knowledge and compiles it into a reasoning-oriented
symbolic IR that grounds LLM proposals. 
}
\label{fig:framework}
\end{figure*}

\subsection{Symbolic Analysis Engine}

We employ the graph-pair decision diagram (GPDD) 
\cite{Shi-GPDD-2013}
for symbolic circuit analysis.
Given a linear-device netlist representing a macromodel, 
GPDD constructs a decision diagram composed of symbolic device parameters, 
from which the transfer function can be derived.
It further supports accuracy-preserving dominant-term extraction and
the identification of high-frequency complex-conjugate poles
\cite{Li-Shi-TCAD-2025}.
However, using these symbolic expressions automatically for design
reasoning through traditional programming remains difficult.

%% file: doc/ch03_method.tex
\section{Method}

\subsection{Framework Overview}
\label{sec:method_overview}

As shown in Figure~\ref{fig:framework},
the proposed Symbolic Harness automates 
a design reasoning loop.
Given a macromodel netlist
and an initial parameter set $\mathcal{X}^{(0)}$,
the framework seeks parameter updates that make
the design metrics in $\mathcal{M}$
satisfy the given specifications.
Accordingly, the design state at round $k$ is represented as
\begin{equation}
    \mathbf{state}^{(k)}
    =
    \left(
        \mathcal{X}^{(k)},
        \mathcal{M}^{(k)}
    \right).
    \label{eq:state}
\end{equation}

The netlist is first processed by the symbolic engine to derive 
the transfer function $H(s)$.
The parameter set $\mathcal{X}^{(k)}$ then guides
dominant-term simplification and extraction of PZs.
The resulting symbolic knowledge is subsequently compiled into the
symbolic IR.
The metric set $\mathcal{M}^{(k)}$ contains the basic frequency-domain
performance metrics,
including $A_{DC}$, GBW and PM,
of the current parameter set $\mathcal{X}^{(k)}$.
Since the GPDD can serve as a computational graph, 
the frequency response can be evaluated accurately 
by substituting $\mathcal{X}^{(k)}$ into the diagram, 
without invoking a costly circuit simulator.

\subsection{Symbolic Knowledge Generation}

\begin{figure}[t]
\centering
\includegraphics[width=0.7\linewidth]{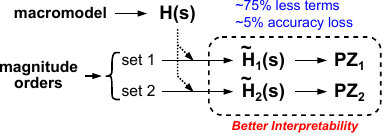}
\caption{Complementary symbolic artifacts: complete $H(s)$ for
numerical evaluation, with its simplified form $\widetilde{H}(s)$ and
extracted PZ expressions for interpretable reasoning.}
\label{fig:symbolic}
\end{figure}

Figure~\ref{fig:symbolic}
illustrates the details of symbolic knowledge generation.
A macromodel netlist is given to the symbolic engine,
which returns the symbolic transfer function
\begin{equation}
    \small
    H(s)=\frac{N(s)}{D(s)}
    =\frac{\sum_i n_i s^i}
    {\sum_j d_j s^j}.
    \label{eq:method_transfer}
\end{equation}
The coefficients in the numerator $N(s)$ and denominator $D(s)$
are retained as sum-of-product (SOP) terms,
formed from the macromodel parameters $\mathcal{X}$.
The poles and zeros are the roots of polynomials $D(s)$ and $N(s)$,
respectively.

The transfer function $H(s)$ is then simplified into $\widetilde{H}(s)$
based on the magnitude order of $\mathcal{X}$,
to maintain the dominant system behavior 
while greatly reducing the count of terms
\cite{Li-Shi-TCAD-2025}.
For each parameter $x_i \in \mathcal{X}$, its magnitude order is
estimated as
\begin{equation}
    \small
    o_i=\operatorname{round}\!\left(\log_{10}|x_i|\right).
    \label{eq:mag_order}
\end{equation}
Both $H(s)$ and $\widetilde{H}(s)$ are retained:
$\widetilde{H}(s)$ provides better interpretability for reasoning,
whereas $H(s)$ serves as the reference for numerical evaluation.

The PZ expressions are extracted from $\widetilde{H}(s)$
through an automatic polynomial factorization process
\cite{Li-Shi-TCAD-2025}.
Two forms of factorization are provided for different purposes:
\begin{itemize}
    \item
    \textbf{Form-1} assumes that all roots are separated:
    \begin{equation}
        \small
        p_i = \frac{d_{i-1}}{d_i},
        \quad
        z_i = \frac{n_{i-1}}{n_i}.
        \label{eq:form1}
    \end{equation}
    Together with the magnitude order of $\mathcal{X}$,
    the location of PZs can be estimated.
    This form is mainly used to check the existence of 
    RHP poles and PZ cancellation.

    \item
    \textbf{Form-2} combines two nearby roots ${r_m, r_n}$
    into a second-order form:
    \begin{equation}
        \small
        \left(1+\frac{s}{r_m}\right)
        \left(1+\frac{s}{r_n}\right)
        \rightarrow a s^2 + b s + 1.
    \label{eq:form2}
    \end{equation}
    The proximity of two roots is determined 
    based on their estimated locations in form-1.
    This form is mainly used to model conjugate pole pairs.
\end{itemize}

Note that the $\widetilde{H}(s)$ and PZ expressions
need to be re-derived in each round,
as the change of $\mathcal{X}$ may alter the magnitude orders.

\subsection{Reasoning-oriented Symbolic Representation}
\label{sec:symbolic_ir}

The generated symbolic expressions 
are not directly sent to the LLM for reasoning.
Instead, we propose symbolic IR to reorganize this raw information,
which can be written as
\begin{equation}
    \mathrm{IR}^{(k)}=\{\mathcal{S}^{(k)},\mathcal{V}^{(k)},\mathcal{E}^{(k)}\},
\label{eq:ir_bundle}
\end{equation}
where $\mathcal{S}^{(k)}$ is the symbolic summary,
$\mathcal{V}^{(k)}$ is the validated control universe, and
$\mathcal{E}^{(k)}$ is the one-step formula evidence.

\paragraph{Symbolic summary.}
This part summarizes all the derived symbolic artifacts 
by the symbolic engine,
including $H(s)$, $\widetilde{H}(s)$ 
and the two forms of PZ expressions.
For each PZ entry, 
the following extra information is attached:
\begin{itemize}
    \item
    RHP warning flag,
    unless the sign of all terms in the corresponding PZ expression is positive,
    this heuristic flag will be true;
    \item
    the estimated log-scale location,
    equal to the magnitude order of the expression;
    \item
    precise numerical value,
    computed by substituting $\mathcal{X}$ into $H(s)$,
    then solving for the roots of $N(s)$ or $D(s)$.
\end{itemize}
Additionally, the discriminant condition
$b^2 - 4a \ge 0$
for each potential pole pair is provided 
by substituting the actual SOP expressions for $a$ and $b$.

\paragraph{Validated control universe.}

Not every parameter in $\mathcal{X}$ is a valid control variable.
Parameter controllability is represented 
as a validated control universe $\mathcal{V}$ 
determined by three types of constraints:
\begin{itemize}
    \item
    \textbf{Lock status.}
    Locked parameters cannot be modified,
    such as a fixed load capacitance $C_L$.

    \item
    \textbf{Valid range.}
    Each controllable parameter
    remains within its prescribed range,
    such as restricting the transconductance $G_m$
    to between $10^{-5}$ and $10^{-3},\mathrm{S}$.

    \item
    \textbf{Coupled parameters.}
    Multiple parameters may need to be adjusted jointly,
    such as maintaining $G_mR_o \approx 100$ to ensure sufficient stage gain.
\end{itemize}
The validated control universe is user-configurable:
parameter ranges may be relaxed and locked parameters may be released
to reflect application-specific preferences.
For example, an area preference can be coarsely encoded by limiting
the allowable range of compensation capacitors, since larger
capacitors generally occupy more layout area.

\begin{figure}[t]
\centering
\includegraphics[width=0.9\linewidth]{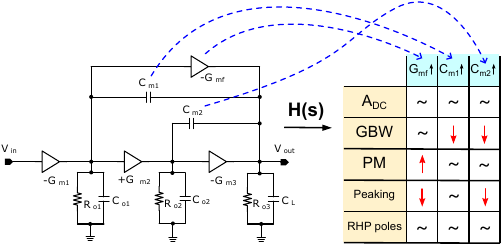}
\caption{An example of one-step formula evidence. Upward and downward
arrows denote positive and negative parameter-metric correlations,
while wavy lines denote no correlation.}
\label{fig:probe}
\end{figure}

\paragraph{One-step formula evidence.}
The last piece of symbolic IR is 
a set of probe evidence.  
As illustrated in Figure~\ref{fig:probe}, the symbolic engine applies
positive and negative one-step perturbations to each admissible
parameter and observes the resulting metric changes.
The evidence $\mathcal{E}^{(k)}$ records these directional
parameter-metric correlations, together with changes in RHP-pole
count and peaking risk, to ground subsequent LLM reasoning.

\subsection{Knowledge-Guided Topology Reasoning}
\label{sec:topology_reasoning}

The symbolic IR is provided to the LLM together 
with the current metric set $\mathcal{M}^{(k)}$, 
the action history $\mathcal{H}^{(k-1)}$ from the previous round, 
and the shared design instruction $\mathcal{I}$.
The instructions $\mathcal{I}$ organize the design objectives 
into three sequential levels.
A candidate advances to the next level only after satisfying the
requirements of the current level.
\begin{itemize}
    \item
    \textbf{Level-1:}
    no RHP pole exists;
    \item
    \textbf{Level-2:}
    meet the basic feasibility requirements of
    $A_{DC} \ge 100~\mathrm{dB}$,
    $PM \ge 30^\circ$ and $GBW \ge 1~\mathrm{MHz}$;
    \item
    \textbf{Level-3:}
    further improve PM and GBW,
    reduce compensation capacitance,
    and suppress magnitude peaking.
\end{itemize}

Following a structured output schema, 
the LLM proposes $N$ parameter-update candidates
($N=10$ by default). 
Each candidate specifies the proposed update, 
its expected benefits and risks, 
and the supporting evidence. 
If an updated parameter is subject to a coupled design constraint, 
the associated parameters are adjusted jointly.

\subsection{Evaluation and Iteration}
\label{sec:verification_iteration}

The LLM output is first parsed by a local translator into
formalized actions of parameter adjustment.
The proposed actions are then deterministically revalidated against
$\mathcal{V}^{(k)}$ to prevent LLM constraint violations.

For every valid action,
the new parameter set is sent to the symbolic engine,
to evaluate its corresponding design metrics.
A deterministic priority check is implemented locally 
to mirror the instruction $\mathcal{I}$: 
candidates with RHP poles are first rejected, 
those failing the $A_{DC}$, GBW, or PM requirements are then filtered out, 
and the remaining feasible candidates are ranked using a figure of merit (FoM):
\begin{equation}
    \small
    \begin{aligned}
        \mathrm{FoM}
        &= \Phi_{\mathrm{PM}}
        + \log_{2}\left(\frac{GBW}{1~\mathrm{MHz}}\right)
        - \frac{C_{total}}{1~\mathrm{pF}}
        - R_{\mathrm{peak}}.
    \end{aligned}
    \label{eq:soft_fom}
\end{equation}
where $\Phi_{\mathrm{PM}}$ is the phase-margin score written as:
\begin{equation}
    \small
    \Phi_{\mathrm{PM}}
    =
    \begin{cases}
        0, & PM < 30^\circ,\\
        \dfrac{\min(PM,90^\circ)-30^\circ}{1^\circ}, & PM \ge 30^\circ,
    \end{cases}
    \label{eq:soft_pm}
\end{equation}
$C_{total}$ is the total compensation capacitance,
and $R_{\mathrm{peak}}$ the maximum upward rise 
observed on the magnitude curve, measured in dB.
The candidate with the best FoM score is 
selected to construct $\mathbf{state}^{(k+1)}$,
the initial state of the next round.
Whether accepted or rejected, 
each action is recorded 
to form the compact history $\mathcal{H}^{(k)}$ 
used in subsequent reasoning rounds.
Detailed reasoning traces are also stored locally 
for human inspection.

Iteration terminates when the round budget is exhausted, 
after which SPICE is invoked only for final consistency checking.
Overall, the Symbolic Harness closes the derive-and-reason loop by
deterministically evaluating LLM-proposed actions and feeding the
verified outcomes into subsequent iterations.
This closed-loop process grounds each design update in symbolic
evidence and verified circuit behavior.

%% file: doc/ch04_experiments.tex
\begin{table*}[t]
\centering
\caption{Twenty published cases in benchmark.}
\label{tab:benchmark_cases}
\tiny
\setlength{\tabcolsep}{2.4pt}
\renewcommand{\arraystretch}{0.86}
\begin{tabular}{lp{0.38\textwidth}lrrrcc}
\toprule
\multirow{2}{*}{\textbf{Topology}} & \textbf{Full name} & \textbf{Ref.} &
\multicolumn{3}{c}{\textbf{Complexity}} &
\multicolumn{2}{c}{\textbf{Initial performance}} \\
\cmidrule(lr){4-6}\cmidrule(lr){7-8}
& & & \textbf{Poles} & \textbf{Zeros} & \textbf{Terms} &
\textbf{RHP poles} & \textbf{PM} \\
\midrule
ACBC & AC-Boosting Compensation & \cite{Peng-ACBC-2004} & 4 & 2 & 70 & 0 & $-52.9^\circ$ \\
AFFC & Active Feedback Frequency Compensation & \cite{Lee-AFFC-2003} & 4 & 2 & 65 & 2 & $268.0^\circ$ \\
CIAC & Compensation with Impedance Adapting Cell & \cite{Peng-IAC-2011} & 5 & 3 & 81 & 2 & $251.4^\circ$ \\
DFCFC & Damping-Factor-Control Frequency Compensation & \cite{Leung-DFCFC-2000} & 4 & 2 & 79 & 0 & $-24.7^\circ$ \\
DFCFC2 & DFCFC type 2 & \cite{Leung-DFCFC-2000} & 4 & 2 & 69 & 0 & $-26.1^\circ$ \\
IAC & Impedance Adapting Compensation & \cite{Peng-IAC-2011} & 4 & 2 & 68 & 0 & $-57.3^\circ$ \\
MNMC & Multi-path Nested Miller Compensation & \cite{Leung-NMCF-2001} & 3 & 2 & 59 & 0 & $-53.7^\circ$ \\
NCFF & Nested Compensation with Feedforward & \cite{Leung-NMCF-2001} & 3 & 2 & 22 & 0 & $-71.9^\circ$ \\
NGCC & Nested Gm-C Compensation & \cite{Leung-NMCF-2001} & 3 & 2 & 62 & 0 & $-73.2^\circ$ \\
NMC & Nested Miller Compensation & \cite{Huijsing-NMC-1985} & 3 & 2 & 47 & 0 & $-108.3^\circ$ \\
NMCCB & NMC with Current Buffer & \cite{Garimella-NMCCB-2011} & 5 & 3 & 67 & 2 & $236.0^\circ$ \\
NMCF & NMC with Feedforward & \cite{Leung-NMCF-2001} & 3 & 2 & 53 & 0 & $-70.1^\circ$ \\
NMCNR & NMC with Nulling Resistor & \cite{Leung-NMCNR-1999} & 5 & 3 & 99 & 0 & $-59.1^\circ$ \\
NMCVB & NMC with Voltage Buffer & \cite{Hassan-NMCVB-2018} & 5 & 3 & 70 & 0 & $-13.9^\circ$ \\
RAFFC & Reversed Active Feedback Frequency Compensation & \cite{Grasso-RAFFC-2007} & 4 & 2 & 68 & 0 & $16.1^\circ$ \\
RNMCF & Reverse NMC with Feedforward & \cite{Mita-RNMC-2003} & 3 & 2 & 53 & 0 & $-2.9^\circ$ \\
RNMCFNR & Reverse NMC with Feedforward and Nulling Resistor & \cite{Mita-RNMC-2003} & 5 & 3 & 114 & 0 & $-62.6^\circ$ \\
SCAFC & Single Capacitor Active Feedback Compensation & \cite{Guo-SCAFC-2009} & 4 & 2 & 37 & 2 & $247.5^\circ$ \\
SMFFC & Single Miller capacitor Feedforward Frequency Compensation & \cite{Fan-SMFFC-2005} & 3 & 2 & 34 & 0 & $-22.0^\circ$ \\
TCFC & Transconductance with Capacitances Feedback Compensation & \cite{Peng-TCFC-2005} & 4 & 2 & 66 & 0 & $-5.2^\circ$ \\
\bottomrule
\end{tabular}
\renewcommand{\arraystretch}{1.0}
\end{table*}

\begin{table}[t]
\centering
\caption{Ten novel cases in benchmark.}
\label{tab:novel_benchmark_cases}
\tiny
\setlength{\tabcolsep}{5pt}
\begin{tabular}{lrrrcc}
\toprule
\multirow{2}{*}{\textbf{Topology}} & \multicolumn{3}{c}{\textbf{Complexity}} &
\multicolumn{2}{c}{\textbf{Initial performance}} \\
\cmidrule(lr){2-4}\cmidrule(lr){5-6}
& \textbf{Poles} & \textbf{Zeros} & \textbf{Terms} &
\textbf{RHP poles} & \textbf{PM} \\
\midrule
novel-0 & 5 & 3 & 96 & 0 & $-11.0^\circ$ \\
novel-1 & 6 & 4 & 194 & 2 & $293.3^\circ$ \\
novel-2 & 6 & 4 & 228 & 2 & $12.9^\circ$ \\
novel-3 & 5 & 3 & 94 & 0 & $7.9^\circ$ \\
novel-4 & 5 & 3 & 86 & 0 & $-15.3^\circ$ \\
novel-5 & 5 & 3 & 73 & 0 & $17.6^\circ$ \\
novel-6 & 5 & 3 & 93 & 0 & $-83.6^\circ$ \\
novel-7 & 5 & 4 & 115 & 0 & $-22.0^\circ$ \\
novel-8 & 5 & 3 & 76 & 0 & $-16.8^\circ$ \\
novel-9 & 5 & 3 & 68 & 0 & $-10.2^\circ$ \\
\bottomrule
\end{tabular}
\end{table}

\section{Experiments}

\subsection{Experimental Setup}
\label{sec:experimental_setup}

We evaluate eight LLMs
to assess their ability to perform analog topology design reasoning
with and without Symbolic Harness,
including 
DeepSeek-v4-flash and DeepSeek-v4-pro~\cite{DeepSeekV4-2026},
Qwen3.6-flash~\cite{Qwen36Flash-2026},
MiMo-v2.5-pro~\cite{MiMoV25Pro-2026},
GLM-5~\cite{GLM5-2026},
Gemini-3.5-flash~\cite{Gemini35Flash-2026},
GPT-5.5~\cite{GPT55-2026},
and Claude-fable-5~\cite{ClaudeFable5-2026}.
All LLM calls use temperature 0.2.
The symbolic engine was deployed on a cloud server, 
with all interactions managed through a backend API. 
LLM inference was performed via commercial APIs.

\paragraph{Benchmark.}
The benchmark comprises 20 three-stage Op-Amp topologies
selected from high-tier publications, each featuring a representative
compensation network, and 10 novel topologies constructed by
recombining different compensation strategies and reviewed by analog
design experts.
Tables~\ref{tab:benchmark_cases} and
\ref{tab:novel_benchmark_cases} 
also show the count of PZs 
and number of terms in the full transfer functions,
to give an intuitive view of the complexity of each topology.
For each topology, the symbols present in its netlist are initialized
by parameter group using the common values in
Table~\ref{tab:initial_parameters}.

\paragraph{Baselines.}
To examine whether the proposed Symbolic Harness provides more
effective reasoning support than existing numerical-feedback and
knowledge-retrieval paradigms, we compare three reasoning contexts
across all LLMs.
All contexts receive the numerical metrics, unified
parameter ranges, 
and action histories accumulated in previous rounds; 
they differ only in the knowledge exposed to the LLM:
\begin{itemize}
    \item
    \textbf{Metrics,}
    which provides no additional design knowledge beyond numerical
    feedback, representing the simulation-driven paradigm.
    
    \item
    \textbf{Retrieval,}
    which augments numerical feedback with relevant passages retrieved
    from the original papers of the 20 published topologies.
    The same collection of papers is used for novel cases.

    \item
    \textbf{Symbolic-IR,}
    which provides the proposed symbolic IR derived
    specifically from the input topology.
\end{itemize}

\paragraph{Evaluation and success criterion.}

During each reasoning round, candidate actions are evaluated by the
symbolic engine.  The engine substitutes the proposed parameter values
to compute the frequency response and measure $A_{DC}$, 
PM, GBW, and peaking. We control the
round budget to compare how quickly each input condition turns verified
feedback into a feasible design, and whether extra loops resolve
failures.

Following the priority levels defined in
Section~\ref{sec:topology_reasoning}, a model--circuit trial passes once
it satisfies the Level-1 and Level-2 requirements within the round
budget: no RHP poles, $A_{DC}\ge100$ dB, PM $\ge30^\circ$, and
GBW $\ge1$ MHz.
Any remaining rounds are used to pursue the Level-3 optimization
objectives while preserving feasibility.
After the symbolic loop terminates, 
the final state is independently
checked using NGSPICE
\cite{NGSPICE}.

\begin{table}[t]
\centering
\caption{Initial parameter values for all topologies.}
\label{tab:initial_parameters}
\scriptsize
\setlength{\tabcolsep}{4pt}
\begin{tabular}{lll}
\toprule
\textbf{Group} & \textbf{Symbol examples} & \textbf{Initial value} \\
\midrule
Transconductance
    & $G_m, G_{mf}, G_{mc}$
    & $100\,\mu\mathrm{S}$ \\
Compensation resistance
    & $R_z, R_c$
    & $10\,\mathrm{k}\Omega$ \\
Output resistance
    & $R_o$
    & $1\,\mathrm{M}\Omega$ \\
Compensation capacitance
    & $C_c, C_m$
    & $1\,\mathrm{pF}$ \\
Parasitic capacitance
    & $C_o$
    & $0.1\,\mathrm{pF}$ \\
Load capacitance
    & $C_L$
    & $10\,\mathrm{pF}$ \\
\bottomrule
\end{tabular}
\end{table}

\begin{figure*}[t]
\centering
\includegraphics[width=0.825\textwidth]{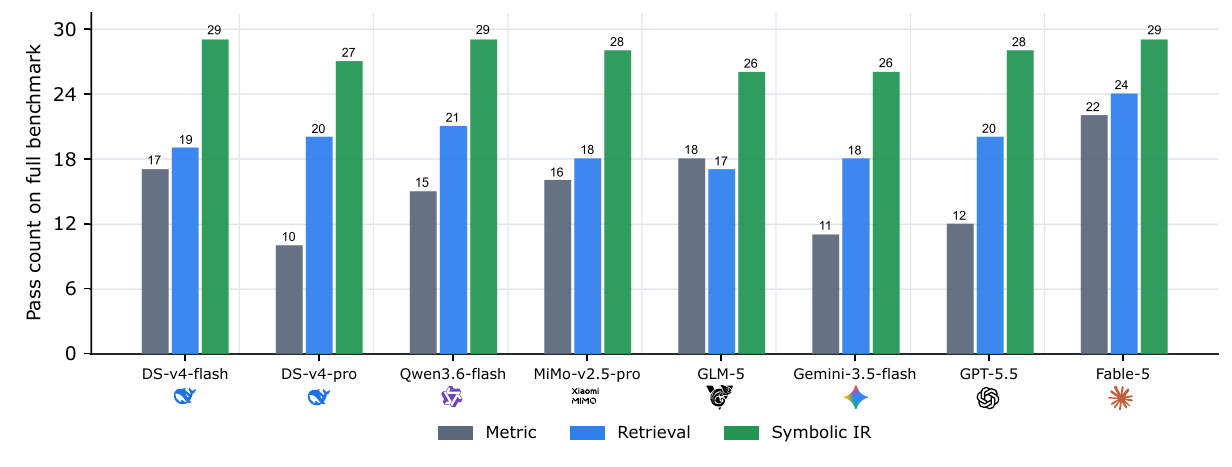}
\caption{Pass counts of Metrics, Retrieval, and Symbolic-IR across eight
LLMs on the full benchmark under a two-round budget.}
\label{fig:main_results}
\end{figure*}

\begin{figure*}[t]
\centering
\includegraphics[width=0.8\textwidth]{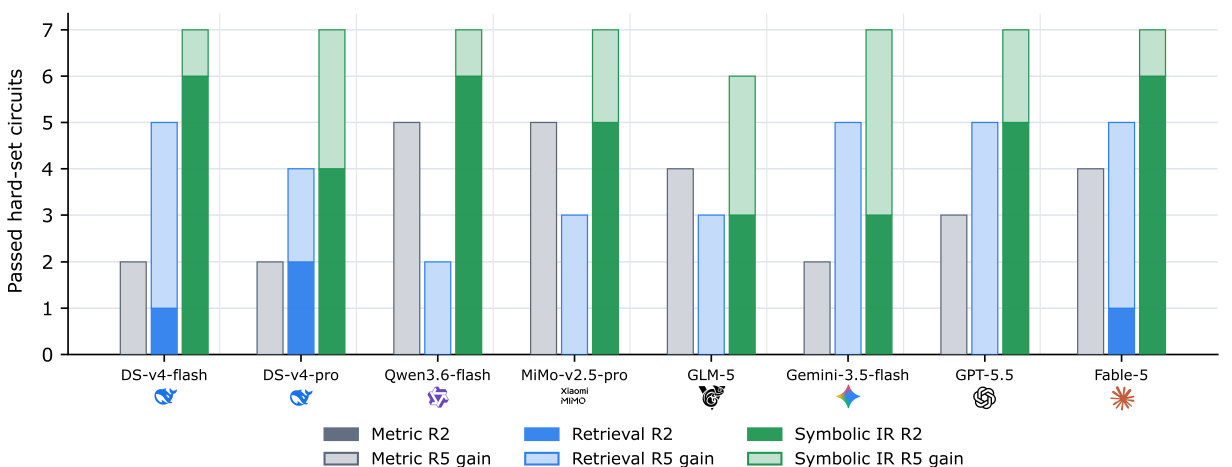}
\caption{Pass counts on the seven hard-subset topologies across eight
LLMs. Dark bars show the two-round results, and light extensions show
the additional topologies passed by round five.}
\label{fig:experiment_hardset}
\end{figure*}

\subsection{Main Results}
\label{sec:main_results}

Figure~\ref{fig:main_results} reports the pass rates under a \emph{two-round}
budget across the 30 topologies and eight LLMs, yielding 240
trials per condition.
Symbolic-IR passes 222 trials (92.5\%), 
substantially outperforming Metrics
(121, 50.4\%) and Retrieval (157, 65.4\%).
NGSPICE agreed with the symbolic engine on all 720 pass/fail
outcomes, confirming the reported pass rates. Differences were
below 1\% for $A_{DC}$ and GBW and below 3\% for PM.
This improvement is consistent across all eight LLMs, demonstrating
that the benefit of Symbolic-IR is robust across different models.

\paragraph{Failure cases.}
The two-round failures concentrate in seven topologies: 
CIAC, NCFF, NMCCB, SCAFC, novel-1, novel-4, and novel-8, 
which form the hard subset for further analysis.
As shown in Figure~\ref{fig:experiment_hardset}, extending the budget
to \emph{five} rounds allows Symbolic-IR to pass 55/56 trials (98.2\%), with
consistent improvements across all eight LLMs,
whereas Metrics and Retrieval still leave many trials unresolved.

\paragraph{Pass rate versus symbolic complexity.}
Neither the PZ count nor the
number of terms in $H(s)$ exhibits a clear monotonic relationship with
the pass rate across the seven hard-subset topologies.
Therefore, explaining why topology reasoning succeeds or fails
requires an in-depth examination of the underlying reasoning process.


\begin{table}[t]
\centering
\caption{Quality among passing designs for three baselines.}
\label{tab:quality_summary}
\scriptsize
\setlength{\tabcolsep}{4.0pt}
\begin{tabular}{lcccc}
\toprule
\textbf{Baseline} & \textbf{GBW} & \textbf{PM} & \textbf{Cap} & \textbf{GBW/Cap} \\
\midrule
Metrics & 5.55~MHz & 72.5$^\circ$ & 10.41~pF & 0.53~MHz/pF \\
Retrieval & 10.91~MHz & 71.8$^\circ$ & 5.98~pF & 1.82~MHz/pF \\
Symbolic-IR & \textbf{12.47~MHz} & 73.9$^\circ$ & \textbf{5.06~pF} & \textbf{2.46~MHz/pF} \\
\bottomrule
\end{tabular}
\end{table}

\begin{table*}[t]
\centering
\caption{Ablation and repeatability pass counts across four LLMs.
Parentheses show the observed min-max range over five runs.}
\label{tab:full_ablation}
\scriptsize
\newcommand{\rng}[1]{(#1)}
\setlength{\tabcolsep}{2.0pt}
\begin{tabular}{l|cccc|cccc}
\toprule
\multirow{2}{*}{\textbf{Baseline}} &
\multicolumn{4}{c|}{\textbf{Full benchmark (2 rounds)}} &
\multicolumn{4}{c}{\textbf{Hard subset (5 rounds)}} \\
\cmidrule(lr){2-5}\cmidrule(lr){6-9}
& DeepSeek-v4-flash & DeepSeek-v4-pro &
Qwen3.6-flash & Gemini-3.5-flash &
DeepSeek-v4-flash & DeepSeek-v4-pro &
Qwen3.6-flash & Gemini-3.5-flash \\
\midrule
Metrics &
16.2 \rng{15--18} &
10.0 \rng{9--12} &
13.6 \rng{13--15} &
11.8 \rng{11--13} &
1.8 \rng{1--2} &
1.8 \rng{1--2} &
3.8 \rng{3--5} &
2.2 \rng{2--3} \\
Retrieval &
19.0 \rng{18--20} &
20.4 \rng{19--21} &
21.2 \rng{21--22} &
18.0 \rng{17--19} &
4.2 \rng{4--5} &
3.4 \rng{3--4} &
2.2 \rng{2--3} &
5.4 \rng{5--6} \\
\midrule
Raw equations &
20.2 \rng{19--21} &
15.0 \rng{14--16} &
18.4 \rng{17--19} &
19.0 \rng{18--20} &
3.2 \rng{3--4} &
1.0 \rng{1--1} &
4.0 \rng{4--4} &
2.8 \rng{2--3} \\
Numerical PZs &
20.2 \rng{19--21} &
16.0 \rng{15--17} &
19.6 \rng{19--20} &
17.8 \rng{17--19} &
3.2 \rng{3--4} &
3.0 \rng{3--3} &
1.0 \rng{1--1} &
2.0 \rng{2--2} \\
\midrule
Symbolic-IR &
29.0 \rng{28--30} &
26.6 \rng{26--27} &
28.8 \rng{28--29} &
26.0 \rng{26--26} &
6.8 \rng{6--7} &
7.0 \rng{7--7} &
6.6 \rng{6--7} &
7.0 \rng{7--7} \\
\bottomrule
\end{tabular}
\end{table*}

\subsection{Design Quality and Reasoning Case Studies}

Endpoint feasibility alone is insufficient, 
as it does not reveal whether the underlying reasoning process is valid.
A non-IR method may produce a feasible update using a generic or
topology-mismatched rule.
We call this \emph{false-positive reasoning}: the model reaches a
feasible but lower-quality design through incorrect or imprecise
reasoning.

\paragraph{Design quality.}
The higher pass rate is not achieved through overly conservative
designs.
Among passing trials, Table~\ref{tab:quality_summary} shows that
Symbolic-IR achieves the highest average GBW and the lowest average
total compensation capacitance while maintaining comparable PM.
This quality gap reflects the reasoning evidence available to each
baseline. %
Metrics performs worst because, under a limited round budget,
numerical observations provide only local evidence. The LLM therefore
tends to fall back on generic design heuristics, such as increasing the
Miller capacitance to improve PM, 
often producing conservative
designs with significantly larger total compensation capacitance.
Retrieval improves both success and quality by providing directional
design knowledge, but the extracted knowledge depends on source quality,
may rely on assumptions that do not hold across the parameter space, and
has no exact match for novel topologies. 
Symbolic-IR instead derives
topology-specific analytical evidence in each round, providing
well-grounded guidance under all benchmark conditions.

\paragraph{Hard-subset analysis.}
The hard subset provides a focused setting for examining why topology
reasoning fails.
We examine two representative topologies in detail:
\begin{itemize}
    \item
    \textbf{NCFF} has no conventional compensation capacitor, and its
    stability depends on carefully balancing the transconductances $G_{m}$ of
    the gain stages and feedforward paths. 
    For Metrics, limited numerical feedback
    provides only local direction, while the general
    Miller-compensation heuristic is inapplicable to this topology.
    The retrieved publication also does not make the relevant
    parameter-metric dependencies sufficiently explicit; 
    both baselines remain at 0/8 passes after two and five rounds.
    Symbolic-IR reaches 6/8 passes after two rounds 
    and 7/8 after five rounds (the only failure).

    \item
    \textbf{SCAFC} contains a current-buffer compensation path that
    creates a design trap: increasing the compensation capacitance can
    introduce RHP poles through coupled PZ movement. Metrics cannot
    identify this mechanism from numerical feedback and remains at 0/8
    passes. Retrieval improves from 0/8 to 5/8 as the round budget
    increases from two to five because the publication recommends a
    small capacitance, but the recorded reasoning traces
    do not explain the intrinsic PZ behavior. 
    Symbolic-IR makes this dependency explicit, improving
    from 5/8 passes after two rounds to 8/8 after five rounds.
\end{itemize}

\subsection{Ablation and Repeatability}
\label{sec:ablation_repeatability}

Table~\ref{tab:full_ablation} reports both ablation and repeated-run
results. The ablation isolates the contribution of structured symbolic
IR beyond raw symbolic information or numerical PZ locations. 
The repeated runs assess whether
this advantage remains stable under stochastic LLM generation.
Given the cost of repeated evaluation, 
we conduct the ablation and repeatability experiments 
using only four LLMs:
DeepSeek-v4-flash, 
DeepSeek-v4-pro,
Qwen3.6-flash, and
Gemini-3.5-flash.

\paragraph{Ablation study.}
Two ablation baselines are created:
\begin{itemize}
    \item
    The \textbf{Raw equations} condition
    directly provides $H(s)$, $\widetilde{H}(s)$, and PZ expressions,
    but omits the structured IR.

    \item
    The \textbf{Numerical PZs} condition
    provides $H(s)$ and $\widetilde{H}(s)$ together with precise PZ
    locations rather than PZ expressions, while also omitting the IR.
\end{itemize}
Across all LLMs and evaluation settings, 
the ablations confirm that the
gain comes from structured, topology-specific IR rather than raw
equations or numerical PZs alone.
Transfer functions, PZ information, and probes account for
approximately 10\%, 40\%, and 50\%, respectively, of the pass-count
gain of Symbolic-IR over Metrics.

\paragraph{Repeated-run consistency.}
Across five repeated runs, Symbolic-IR maintains a stable advantage for
every LLM in both two-round and five-round evaluation settings.
This cross-run and cross-model consistency suggests that the structured
IR provides a unified reasoning interface rather than gains tied to a
particular LLM model.

\subsection{Design-Flow Usage and Scope}

The macromodel design results produced by Symbolic Harness can be used
in different stages of a complete analog design flow. They can support
macromodel pre-evaluation during topology synthesis
\cite{Fudan-Syn-TCAD-2023},
or be combined with the abstraction of transistor
circuits into macromodels to generate behavioral constraints
and guide downstream transistor sizing
\cite{Li-Shi-TCAD-2025}.

%% file: doc/ch05_conclusion.tex
\section{Conclusion}

In this work, we present Symbolic Harness, a topology-agnostic
derive-and-reason framework that does not rely on predefined circuit
knowledge. It automatically generates topology-specific analytical
knowledge from macromodel netlists and compiles it into a structured
symbolic IR for LLM reasoning.
Across multiple LLMs and both published and novel topologies, 
Symbolic Harness consistently improves design success and links recorded explanations to circuit mechanisms and verified effects.
Ablation studies further show that these gains 
arise not merely from access to symbolic equations, 
but from organizing them into an explicit, actionable representation. 